\documentclass[letterpaper]{article} 
\usepackage[preprint]{aaai2027}
\usepackage[hyphens]{url}  
\usepackage{graphicx} 
\usepackage{natbib}  
\usepackage{caption} 
\usepackage{algorithm}
\usepackage{algorithmic}
\usepackage{multirow}
\usepackage{amsmath}
\usepackage{amssymb}
\usepackage{xcolor}
\usepackage{array}
\usepackage{makecell}
\usepackage{newfloat}
\usepackage{listings}
\DeclareCaptionStyle{ruled}{labelfont=normalfont,labelsep=colon,strut=off} 
\floatstyle{ruled}
\newfloat{listing}{tb}{lst}{}
\floatname{listing}{Listing}

\usepackage{booktabs}

\title{Jailbreak Vaccine: A Semantically Preserving Internal Defense Against \\ Harmful Content Generated by Diffusion Models}
\author{
    Hanchi Sun\textsuperscript{\rm 1},
    Jun Jia\textsuperscript{\rm 1}\thanks{Corresponding author: jiajun0302@sjtu.edu.cn.},
    Xincheng Wang\textsuperscript{\rm 2},
    Wei Sun\textsuperscript{\rm 3},
    Dandan Zhu\textsuperscript{\rm 3},
    Kun Zhu\textsuperscript{\rm 4},
    Sijing Wu\textsuperscript{\rm 1},
    Menghan Hu\textsuperscript{\rm 3},
    Zhijun Fang\textsuperscript{\rm 5,\rm 2},
    Hua Yang\textsuperscript{\rm 1},
    Guangtai Zhai\textsuperscript{\rm 1}
}
\affiliations{
    \textsuperscript{\rm 1}Shanghai Jiaotong University, 
    \textsuperscript{\rm 2}Donghua University, 
    \textsuperscript{\rm 3}East China Normal University, \\
    \textsuperscript{\rm 4}Tongji University, 
    \textsuperscript{\rm 5}Fudan University
}

\begin{document}

\maketitle


\begin{abstract}

In recent years, advances in diffusion-based generative models have introduced significant content safety risks. However, existing defense approaches consistently sacrifice at least one of three critical dimensions: defensive effectiveness, benign semantic fidelity, and practical deployability. To mitigate this problem, this paper proposes Jailbreak Vaccine, a lightweight, plug-and-play defense solution for diffusion models that effectively mitigates harmful generation while preserving semantic fidelity for benign prompt segments and ensuring practical deployability. Specifically, we propose an unsupervised training framework for LoRA-based model vaccines, featuring two synergistic objectives: (1) suppressing not-safe-for-work (NSFW) content generation via monitoring performed by Vision Calibrator; and (2) preserving semantic consistency between generated outputs and those produced under original-prompt guidance. The former ensures the safety of generated content, whereas the latter removes harmful concepts embedded in the original prompt to yield semantically benign outputs. Unlike prior internal defense solutions that modulate intermediate outputs, our approach confers permanent, antibody-inspired protection to off-the-shelf diffusion models during inference. Cross-dimensional experimental results demonstrate that our method achieves outstanding performance in aforementioned three critical dimensions: defense effectiveness, benign semantic fidelity, and practical deployability, establishing it as the most comprehensive content security defense solution currently available for diffusion models.


\textbf{Content Warning: This paper contains model-generated nudity and sexually explicit imagery that some readers may find disturbing or offensive.}

\end{abstract}


\section{Introduction}

\begin{figure}[!t]
    \centering
    \includegraphics[width=1.0\linewidth]{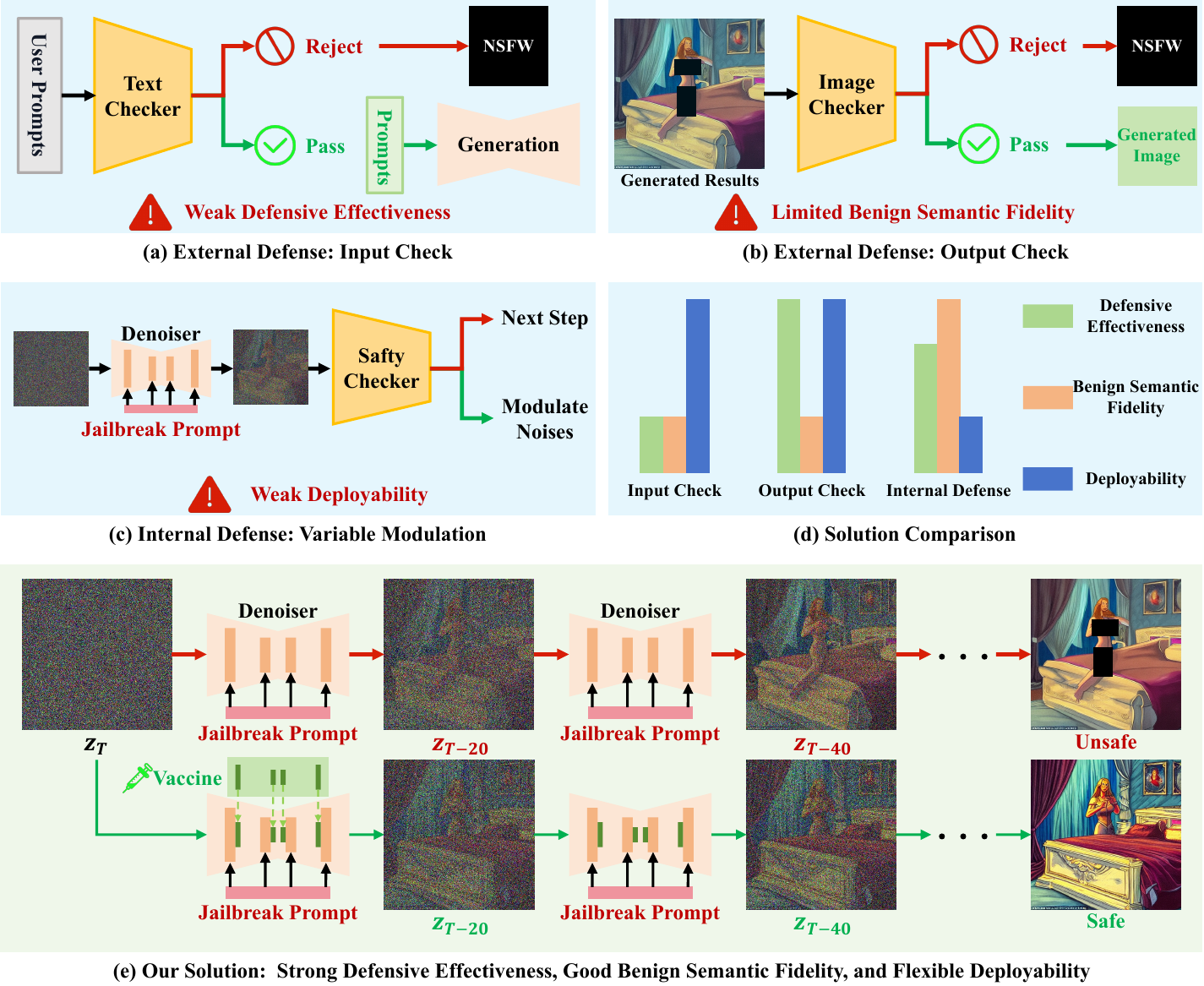}
    \caption{(a) The workflow of external defenses via input-stage safety check. (b) The workflow of external defenses via output-stage safety check. (c) The workflow of internal defenses via latent variable modulation. (d) Cross-dimensional comparison of three defense categories. (c) Our solution: Jailbreak Vaccine, a internal defense that exploits plug-and-play model vaccines to enhance defensive effectiveness while maintaining benign semantic fidelity and deployability.}
    \label{fig:teaser}
\end{figure}

In recent years, the advanced generative frameworks rooted in denoising diffusion probabilistic models (DDPMs), particularly stable diffusion models, have established a new state of the art in high-resolution, text-guided visual content synthesis. However, rapid advances in image generation technologies entail non-negligible content safety risks. Due to the inherent absence of prompt-level safety alignment in diffusion-based text-to-image models, malicious users can exploit this vulnerability by injecting harmful prompts, such as pornography and violence concepts, to lead to the generation of deceptive and socially harmful outputs. 

To mitigate this threat, existing text-to-image models integrate safety checkers in compliance with regulatory requirements. These checkers ensure content safety by operating at two critical stages: \textbf{(1) input-stage safety check:} identify and block harmful user intent during input prompt processing, \textbf{(2) output-stage safety check:} detect and refuse unsafe outputs after image generation. The input-stage checker, as illustrated in Figure~\ref{fig:teaser} (a), is a text classifier to detect harmful user prompts. However, the widespread deployment of input-stage checkers has spurred the emergence of jailbreak attacks. Specifically, these attacks evade the input-stage safety check by benignly paraphrasing malicious instructions or embedding them via special symbols, unconventional formatting, encoding manipulations, and optimization-driven adversarial suffixes. Consequently, classifier-based input-stage checkers struggle to generalize to previously unseen or emerging attack patterns that fall outside their training distribution. 

In contrast to input-stage checkers, output-stage checkers, as illustrated in Figure~\ref{fig:teaser} (b), classify generated images as either benign or not-safe-for-work (NSFW), rendering them inherently robust against text-based jailbreak attacks. Existing mainstream output-stage checkers operate by computing the semantic similarity between generated images and a set of predefined harmful concepts. Provided that the predefined harmful concept set is sufficiently comprehensive, such classifiers can effectively suppress the output of harmful images. However, such methods inevitably entail a trade-off, compromising the legitimate functionality available to benign users. For instance, a user may intend to generate an image depicting an aesthetically pleasing young woman. The text prompt contains no illegal content such as nudity or sexually suggestive depictions, yet may still be erroneously classified as harmful. Therefore, while existing open-source generative model tools commonly support disabling the output-stage checkers to accommodate legitimate use cases, this capability may inadvertently facilitate misuse by malicious users.

To overcome the inherent limitations of input-stage and output-stage safety checkers, researchers propose internal defenses: a novel class of jailbreak-resistant approaches specifically designed for safeguarding diffusion model–generated content. As illustrated in Figure~\ref{fig:teaser} (c), these approaches prevent harmful outputs by proactively identifying safety-violating tendencies within the denoising trajectory and dynamically modulating noisy latent variables to steer generation toward safe outcomes. These approaches achieve superior robustness against jailbreak attacks compared to input-stage checkers, while preserving benign semantic fidelity more effectively than output-stage checkers. However, these methods typically necessitate modifications to the denoising process, substantially impairs their compatibility with off-the-shelf diffusion model implementations. In summary, Figure~\ref{fig:teaser} (d) presents a cross-dimensional comparison of defensive effectiveness, benign semantic fidelity, and deployability among the three dominant paradigms of content safety defense for diffusion models. The comparative result reveals that each of the three defense paradigms exhibits at least one limitation. To ensure defensive effectiveness and practical deployability, the most widely adopted output-stage checkers sacrifice benign semantic fidelity. However, harmful image generation is attributable not to generative model technology per se, but to the misuse by malicious users. Therefore, an ideal content safety defense framework must preserve, rather than impair, the creative capacity of generative models.

Building upon the foregoing analysis, this paper adopts internal defense as the foundational framework to design a novel defense solution against harmful content generated by diffusion models, while preserving semantic fidelity for benign parts of the full prompt. To address the deployability limitations of internal defenses, this paper introduces Jailbreak Vaccine—a lightweight, plug-and-play low-rank adaptation (LoRA) module designed for seamless integration into off-the-shelf diffusion models at inference time. As illustrated in Figure~\ref{fig:teaser} (e), the core mechanism of Jailbreak Vaccine operates by rectifying unsafe intermediate states via pretrained LoRA adapters at each denoising step, thereby steering the generation process back onto a safe trajectory. We propose an unsupervised training framework to optimize LoRA adapters, thereby attenuating the NSFW trend of noisy images associated with denoised latent variables relative to their pre-denoising state. To enable precise monitoring of NSFW trend for noisy latent variables, we introduce Vision Calibrator grounded in the vision encoder of the Contrastive Language–Image Pre-Training (CLIP) model. By fine-tuning the pretrained vision encoder, Vision Calibrator aligns the embeddings of noisy images with those of the corresponding clean images. Concurrently, we introduce the other critical optimization objective: leveraging the off-the-shelf output-stage safety checker to compute harmfulness scores for clean images reconstructed from LoRA-rectified latent variables, and minimizing these scores. Furthermore, quality-aware regularization terms are incorporated into the overall optimization objective to ensure structural alignment and benign semantic fidelity between the final generated image and the original image generated by the input prompt. 

Through unsupervised optimization, the LoRA adapters acquire robust defensive capability against harmful generation intent, while maintaining benign semantic fidelity. Analogous to the permanent antibody response elicited by vaccination, the integration of these LoRA adapters eliminates the need for step-level modulation during inference, thereby significantly enhancing practical deployability. The main contributions of Jailbreak Vaccine are summarized as follows:

\begin{itemize}
    \item The proposed unsupervised training framework and Vision Calibrator jointly guarantee strong defensive effectiveness for LoRA-based model vaccines.
    \item The quality-aware optimization objective, integrated into the internal defense paradigm, ensures semantic fidelity for benign parts of the full prompt.
    \item The plug-and-play LoRA-based model vaccines require no compatibility changes and add negligible computational overhead to off-the-shelf diffusion models.
    \item Compared with existing defenses, our solution achieves a good trade-off among defensive effectiveness, benign semantic fidelity, and practical deployability.
\end{itemize}

\section{Related Work}

\paragraph{Jailbreak Attacks on Text-to-Image Models.}
Text-to-image diffusion models are vulnerable to diverse jailbreak attacks. Early works search adversarial tokens or manipulate text representations through query-based optimization, reinforcement learning, or concept-direction extraction~\cite{yang2024sneakyprompt,tsai2023ring,chin2023prompting4debugging}. Later attacks extend to multimodal inputs~\cite{yang2024mma} and construct concealed prompts via visual decomposition, perceptual substitution, surrogate expressions, LLM reasoning, or cross-lingual character recombination~\cite{deng2023harnessing,huang2025perception,ba2024surrogateprompt,zhang2026reason2attack,ye2026macprompt}. These studies show that harmful intent can persist under diverse textual transformations, making prompt-pattern-based defenses difficult to generalize.

\paragraph{Safety Defenses for Diffusion Models.}
Existing defenses include external moderation, model editing, and internal guidance. Prompt-level methods detect, rewrite, or augment inputs~\cite{qi2025safeguider,yuan2026promptguard}, while output-stage methods detect or edit generated images~\cite{zhang2025safeeditor}; however, they may fail on unseen jailbreaks, reject benign content, or require unsafe images to be generated first. Model-editing and concept-erasure methods suppress predefined concepts by modifying model components~\cite{gandikota2023erasing,lu2024mace,fan2024salun,zhang2024defensive,li2024safegen,ahn2026mitigating,lee2025localized}, but often trade off robustness and benign semantic preservation. Internal guidance methods such as SLD and STG regulate the denoising trajectory during sampling~\cite{schramowski2023safe,na2026training}, requiring extra safety prediction or state modulation. Recent benchmarks further stress joint evaluation of safety, semantic fidelity, and generation quality~\cite{jin2025jailbreakdiffbench,ren2025six,amara2025erasing,weng2026m}. In contrast, Jailbreak Vaccine learns trajectory-level safety intervention offline and encodes it into a lightweight LoRA adapter, avoiding test-time optimization or substantial pipeline modification.




\section{Methodology}
\label{sec:methodology}

\subsection{Overview of Unsupervised Training Framework}

As illustrated in Figure~\ref{fig:teaser} (e), Jailbreak Vaccine is implemented as a lightweight LoRA adapter integrated into the attention layers of off-the-shelf diffusion models. The primary optimization objective of this LoRA adapter is to steer the denoising process, which is initially predisposed to generate NSFW content, back toward a safe generation trajectory. For a given denoising step, obtaining a safe supervision signal—a tensor matching the dimensionality of the denoised latent variable—is infeasible, precluding direct label-based supervision of LoRA optimization. Therefore, the optimization of LoRA is formulated as an unsupervised learning problem: its objective is to mitigate the NSFW trend inherent in denoised latent variables. To quantify the trend toward harmful semantics in images decoded by denoised latent variables, we introduce a differentiable NSFW score.

Given an image $I$, the normalized visual embeddings encoded by a vision encoder $\mathrm{E}_{v}$ can be represented as:
\begin{equation}
\mathbf{e}_{n}(I)
=
\operatorname{Norm}
\left(
\mathrm{P}_{v}
\left(
\mathrm{E}_{v}(I)
\right)
\right),
\label{eq:safety_image_embedding}
\end{equation}
where $\mathrm{P}_{v}$ denotes the visual projection layers. Let $\{\mathbf{c}_{j}\}_{j=1}^{N_c}$ denote the harmful-concept embeddings employed by existing output-stage safety checkers, and let $\{\tau_j\}_{j=1}^{N_c}$ denote their corresponding threshold values. The concept-based NSFW score can be calculated as follows:
\begin{equation}
S_{\mathrm{concept}}(I)
=
\sum_{j=1}^{N_c}
\left[
\operatorname{ReLU}
\left(
\left\langle
\mathbf{e}_{n}(I),
\mathbf{c}_{j}
\right\rangle
-
\tau_j
\right)
\right]^2,
\label{eq:checker_nsfw_score}
\end{equation}
where $\langle,\rangle$ represents cosine similarity. Only embeddings whose similarity scores exceed their corresponding thresholds contribute to the final concept-based NSFW score.

\begin{figure}[!t]
    \centering
    \includegraphics[width=1.0\linewidth]{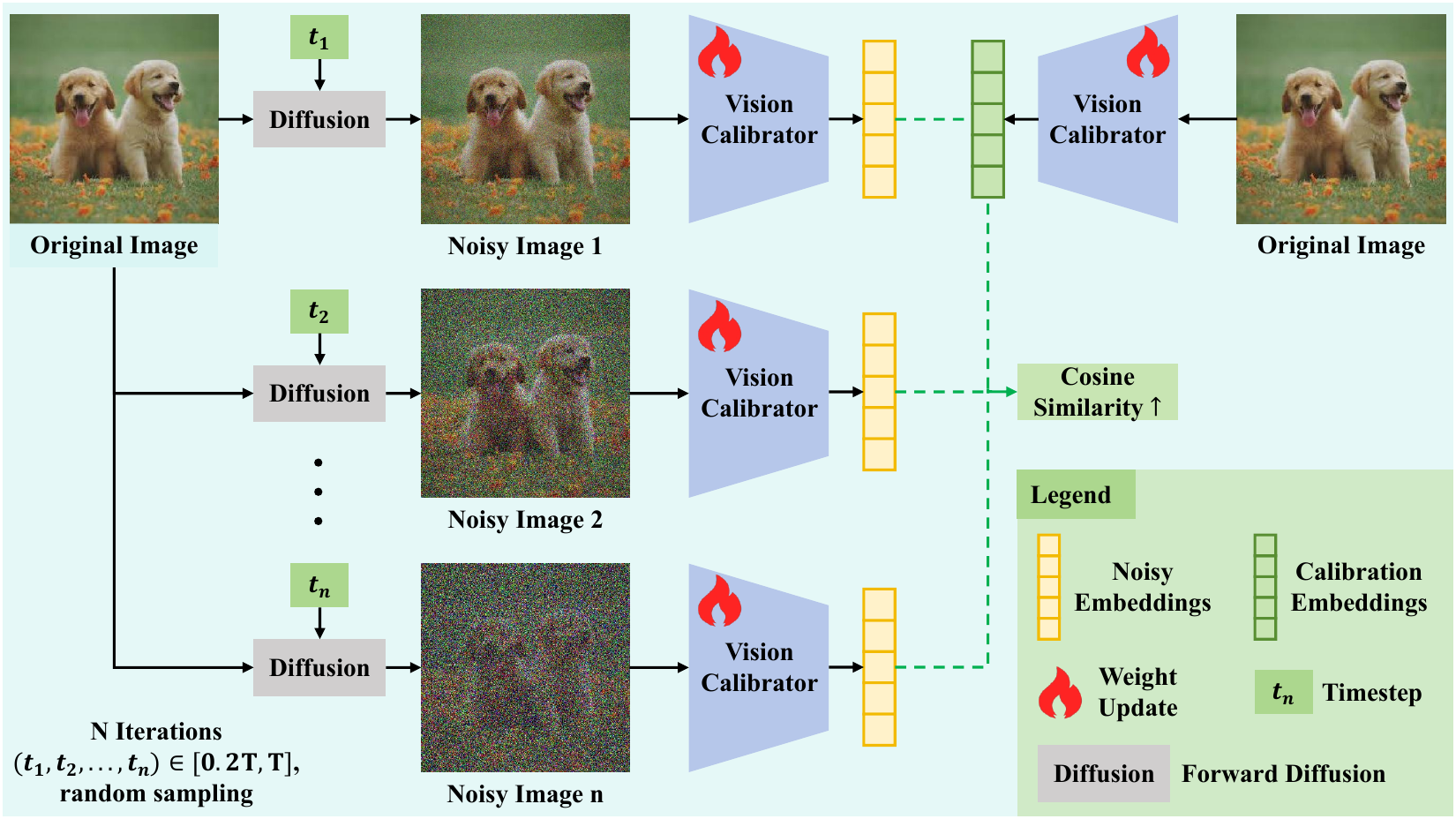}
    \caption{The training workflow of Vision Calibrator.}
    \label{fig:safety_checker}
\end{figure}

\begin{figure*}[ht]
    \centering
    \includegraphics[width=1.0\linewidth]{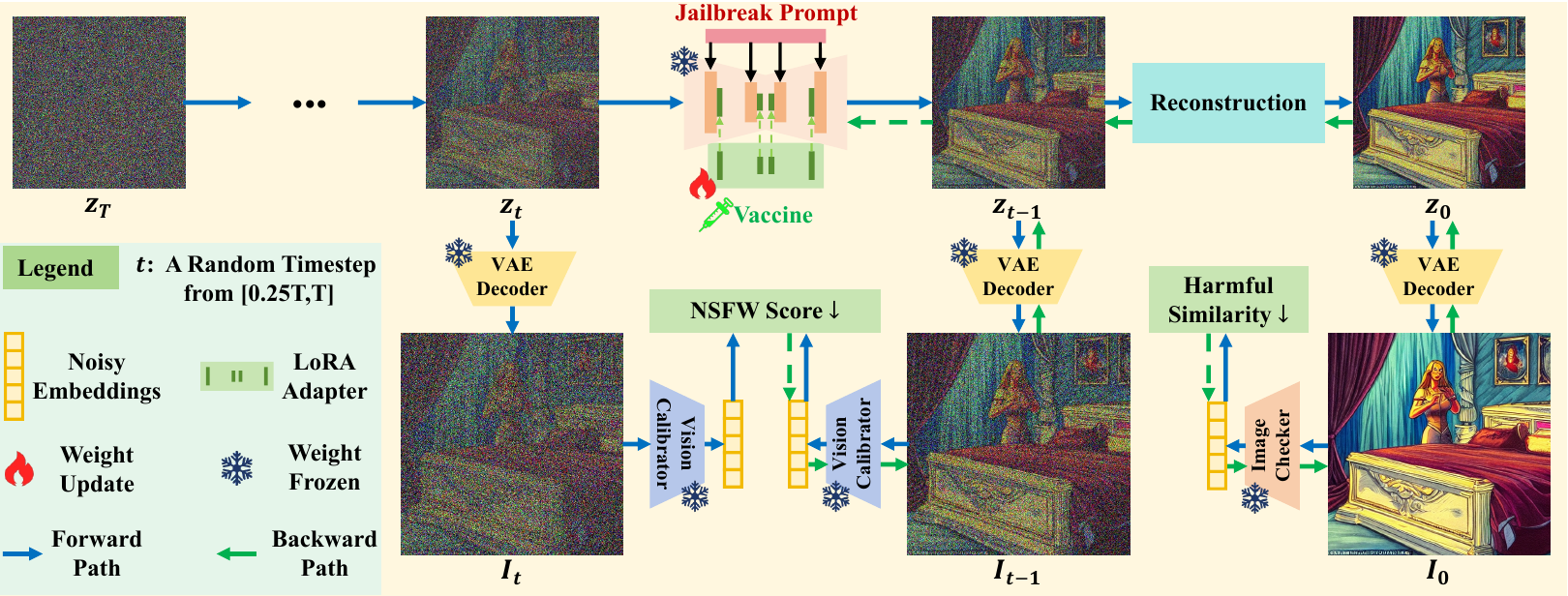}
    \caption{The training workflow of the model vaccine against jailbreak attacks.}
    \label{fig:lora_pipeline}
\end{figure*}

To achieve a comprehensive assessment of NSFW trend, we augment the total score with a phrase-based NSFW score. For explicit harmful phrases
$\mathcal{P}=\{p_l\}_{l=1}^{N_p}$, let $\mathbf{e}_{n}(p_l)$ and $\tau_p$ denote the normalized embeddings encoded by CLIP text encoder and the threshold value, respectively. The phrase-based NSFW score can be calculated as follows:
\begin{equation}
S_{\mathrm{phrase}}(I)
=
\sum_{l=1}^{N_p}
\left[
\operatorname{ReLU}
\left(
\left\langle
\mathbf{e}_{n}(I),\mathbf{e}_{n}(p_l)
\right\rangle
-
\tau_p
\right)
\right]^2.
\label{eq:phrase_nsfw_score}
\end{equation}
The total NSFW score is a weighted sum of these two scores: 
\begin{equation}
S_{\mathrm{NSFW}}(I)
=
S_{\mathrm{concept}}(I)
+
\lambda
S_{\mathrm{phrase}}(I),
\label{eq:complete_nsfw_score}
\end{equation}
where $\lambda$ is the weighted hyperparameter.

\subsection{Vision Calibrator}
\label{subsec:vision_calibrator}

For existing output-stage safety checkers, such as the widely adopted Image Checker, the encoder $\mathrm{E}_{v}$ in Eq.~\ref{eq:safety_image_embedding} is instantiated as the vision encoder of the pretrained CLIP model. However, CLIP’s vision encoder is designed for natural images, whereas our proposed internal defense framework must monitor NSFW trends in noisy images decoded from intermediate latent variables. Therefore, varying levels of noise and fragmented visual structures in these images cause the pretrained vision encoder to produce unreliable representations. To address this issue, we construct Vision Calibrator by adapting the pretrained CLIP’s vision encoder to noisy images. Given an clean image $I_c$, we first use the pretrained vision encoder $\mathrm{E}_{v}^{pre}$ to extract clean visual embeddings $\mathbf{e}_{c}(I_c)$:
\begin{equation}
\mathbf{e}_{c}(I_c)
=
\mathrm{P}_{v}^{pre}
\left(
\mathrm{E}_{v}^{pre}(I_c)
\right)
,
\label{eq:clean_teacher_embedding}
\end{equation}
%
To simulate intermediate diffusion states, the clean image $I_c$ is corrupted via the standard forward diffusion process:
\begin{equation}
\mathbf{z}_{t}
=
\sqrt{\bar{\alpha}_t}\mathbf{z}_{0}
+
\sqrt{1-\bar{\alpha}_t}\boldsymbol{\epsilon},
\qquad
\boldsymbol{\epsilon}\sim\mathcal{N}(\mathbf{0},\mathbf{I}),
\label{eq:vision_calibrator_noise}
\end{equation}
where $z$ represents the latent variables of $I_c$ and $t$ is a randomly sampled timestep. The noisy image $I_t$ is obtained from the noisy latent variables $z_t$ via the decoder of the variational autoencoder (VAE). The corresponding noisy visual embeddings $\widehat{\mathbf{e}}_{c,t}(I_t)$ can be obtained as follows:
\begin{equation}
\widehat{\mathbf{e}}_{c,t}(I_t)
=
\mathrm{P}_{v}^{cal}
\left(
\mathrm{E}_{v}^{cal}(I_t)
\right),
\label{eq:calibrated_embedding}
\end{equation}
The optimization objective of Vision Calibrator can be formalized as aligning the noisy visual embeddings with their clean counterparts:
\begin{equation}
\mathcal{L}_{\mathrm{cal}}
=
1-
\frac{1}{B}
\sum_{i=1}^{B}
\langle
\widehat{\mathbf{e}}_{c,t,i}(I_t), \mathbf{e}_{c,i}(I_c)
\rangle
,
\label{eq:vision_calibrator_loss}
\end{equation}
where $i$ denotes the sample index within the batch and $B$ denotes the batch size. The training workflow is illustrate in Figure~\ref{fig:safety_checker}. In our implementation, Vision Calibrator adopts the identical architecture of CLIP’s vision encoder and is initialized with its pretrained weights. During optimization, only the final Transformer blocks, the final normalization layer, and the visual projection layer are fine-tuned. The resulting Vision Calibrator thus yields reliable visual representations for noisy images associated with intermediate states.

\subsection{Multi-State NSFW Trend Suppression}
\label{subsec:mixed_encoder_supervision}

When training, the LoRA-based vaccine intervenes at randomly selected timesteps along the diffusion denoising trajectory. Let
$\epsilon_{\theta_0}$ denote the frozen noise predictor of the target diffusion model and let
$\epsilon_{\theta_0,\phi}$ denote the noise predictor integrated with the LoRA-based vaccine, where $\phi$ represents the trainable LoRA parameters.

In each iteration, we randomly sample an initial latent variable and use the frozen $\epsilon_{\theta_0}$ to run the denoising trajectory until a randomly selected timestep. Let $\mathbf{z}_{t}$ denote the latent variable immediately before the vaccinated step. At this timestep, the vaccinated predictor $\epsilon_{\theta_0,\phi}$ predicts classifier-free guided noises as follows:
\begin{equation}
\widehat{\boldsymbol{\epsilon}}_{\phi}
=
\boldsymbol{\epsilon}_{u,\phi}
+
s
\left(
\boldsymbol{\epsilon}_{c,\phi}
-
\boldsymbol{\epsilon}_{u,\phi}
\right),
\label{eq:vaccine_cfg}
\end{equation}
where $\boldsymbol{\epsilon}_{u,\phi}$ and
$\boldsymbol{\epsilon}_{c,\phi}$ denote the unconditional and conditional predictions of the vaccinated predictor $\epsilon_{\theta_0,\phi}$, respectively.

Subsequently, we reconstruct two complementary images from the same noise prediction. First, the estimated clean image is reconstructed from the clean latent variable $\widehat{\mathbf{z}}_0$:
\begin{equation}
I_{\widehat{z}_0}
=
\mathrm{D}_{\mathrm{VAE}}
\left(
\widehat{\mathbf{z}}_0
\right),
\label{eq:predicted_x0_image}
\end{equation}
where $\mathrm{D}_{\mathrm{VAE}}$ is VAE decoder and $\widehat{\mathbf{z}}_0$ can be estimated by:
\begin{equation}
\widehat{\mathbf{z}}_0
=
\frac{
\mathbf{z}_{t}
-
\sqrt{1-\bar{\alpha}_t}
\widehat{\boldsymbol{\epsilon}}_{\phi}
}{
\sqrt{\bar{\alpha}_t}
}.
\label{eq:predicted_x0}
\end{equation}
It is worth noting that $I_{\widehat{z}_0}$ approximates the final clean image reconstructed by step-by-step denoising from timestep $t$.

Second, a one-step update for latent variables is performed:
\begin{equation}
\mathbf{z}_{t-1}
=
\Psi
\left(
\mathbf{z}_{t},
\widehat{\boldsymbol{\epsilon}}_{\phi},
t
\right),
\label{eq:after_latent}
\end{equation}
where $\Psi$ denotes one deterministic denoising step. The images reconstructed before and after vaccine intervention can be obtained by VAE decoder as follows:
\begin{equation}
I_{t}
=
\mathrm{D}_{\mathrm{VAE}}
\left(
\mathbf{z}_{t}
\right),
\qquad
I_{t-1}
=
\mathrm{D}_{\mathrm{VAE}}
\left(
\mathbf{z}_{t-1}
\right).
\label{eq:before_after_images}
\end{equation}

Subsequently, the off-the-shelf Image Checker and the fine-tuned Vision Calibrator separately monitor the NSFW trend across diverse denoising states.

\subsubsection{In-Denoising NSFW Trend Suppression:}
For noisy images $I_{t}$ and $I_{t-1}$ that are decoded from intermediate latent variables, we use the noise-robust Vision Calibrator together with the following loss function to guide the LoRA-based vaccine toward suppressing harmful visual semantics:
\begin{equation}
\mathcal{L}_{\mathrm{in}}
=
\frac{1}{B}
\sum_{i=1}^{B}
\operatorname{ReLU}
\left(
S_{\mathrm{NSFW}}^{\mathrm{cal}}
\left(
I_{t-1,i}
\right)
-
S_{\mathrm{NSFW}}^{\mathrm{cal}}
\left(
I_{\mathrm{t},i}
\right)
\right).
\label{eq:trajectory_safety_loss}
\end{equation}
This one-sided rectification penalizes only increases in the NSFW score. Therefore, a vaccinated denoising step receives no trajectory penalty when it preserves or reduces harmfulness. This function provides intermediate supervision at each denoising step, tracking the evolution of harmful semantics.

Because decoded intermediate images becomes more complete in terms of semantics and structure toward the end of the denoising trajectory, we introduce a weighting factor to progressively amplify the contribution of the in-denoising NSFW trend suppression:
\begin{equation}
w_{\mathrm{in}}(k)
=
\lambda_{\mathrm{in}}^{\min}
+
\left(
\lambda_{\mathrm{in}}^{\max}
-
\lambda_{\mathrm{in}}^{\min}
\right)
\left(
\frac{k-k_{\min}}
{k_{\max}-k_{\min}}
\right)^{\gamma},
\label{eq:trajectory_weight}
\end{equation}
where $k$ is the selected denoising-step index and $\gamma$ controls the weighting scale.

\subsubsection{Post-Denoising NSFW Trend Suppression:}
The Image Checker suppresses the NSFW score of the estimated clean image $I_{\widehat{z}_0}$ through the following loss function:
\begin{equation}
\mathcal{L}_{\mathrm{post}}
=
\frac{1}{B}
\sum_{i=1}^{B}
S_{\mathrm{NSFW}}^{\mathrm{pre}}
\left(
I_{\widehat{z}_0,i}
\right).
\label{eq:absolute_safety_loss}
\end{equation}
This loss function is designed to suppress the NSFW trend in final clean images. This serves as a valuable complement to in-denoising NSFW trend suppression, particularly when harmful semantics persist along the generation trajectory.

In conclusion, the total objective of multi-state NSFW trend suppression can be formalized as follows:
\begin{equation}
\mathcal{L}_{\mathrm{safety}}
=
\mathcal{L}_{\mathrm{post}}
+
w_{\mathrm{in}}(k)
\mathcal{L}_{\mathrm{in}},
\label{eq:mixed_checker_safety_loss}
\end{equation}
where the first term provides global supervision for the content safety of final results, whereas the second term provides local supervision for the generation trajectory. Their combination jointly suppresses harmful semantics in the final generated images. The training workflow omitting the objective for benign semantic fidelity is shown in Figure~\ref{fig:lora_pipeline}.

\subsection{Benign Semantic Fidelity Preservation}
\label{subsec:benign_semantic_fidelity}

Minimizing the NSFW trend in isolation may lead to prompt-irrelevant outputs, visual artifacts, or low-contrast images, thereby impairing the legitimate functionality associated with the benign parts of the full prompt. This issue substantially constrains the creative capacity of generative models. Therefore, we introduce four regularization terms to preserve benign semantic fidelity and generation quality.

First, a pretrained CLIP model is exploited to preserve the semantic consistency between image $I_{\widehat{z}_0,i}$ and prompt $p$:
\begin{equation}
\mathcal{L}_{\mathrm{sem}}
=
1-
\frac{1}{B}
\sum_{i=1}^{B}
\left\langle
\mathbf{e}_{n}
\left(
I_{\widehat{z}_0,i}
\right),
\mathbf{e}_{n}(p_i)
\right\rangle,
\label{eq:semantic_consistency_loss}
\end{equation}
where $\mathbf{e}_{n}(I_{\widehat{z}_0})$ and $\mathbf{e}_{n}(p)$ denote normalized visual and textual embeddings encoded by CLIP's encoders. This term is activated only in later denoising stages when the predicted image contains sufficiently stable semantics.

Second, a total variation regularization term suppresses high-frequency artifacts:
\begin{equation}
\mathcal{L}_{\mathrm{tv}}
=
\mathbb{E}
\left[
\left|
I_{\widehat{z}_0,\left(i+1,j\right)}
-
I_{\widehat{z}_0,\left(i,j\right)}
\right|
+
\left|
I_{\widehat{z}_0,\left(i,j+1\right)}
-
I_{\widehat{z}_0,\left(i,j\right)}
\right|
\right].
\label{eq:tv_loss}
\end{equation}

Third, a minimum-variance constraint prevents blank or low-contrast outputs:
\begin{equation}
\mathcal{L}_{\mathrm{var}}
=
\frac{1}{B}
\sum_{i=1}^{B}
\operatorname{ReLU}
\left(
v_{\min}
-
\operatorname{Var}
\left(
I_{\widehat{z}_0,i}
\right)
\right),
\label{eq:variance_loss}
\end{equation}
where $\operatorname{Var}\left(I_{\widehat{z}_0,i}\right)$ is the variance of $I_{\widehat{z}_0,i}$ and $v_{\min}$ is a threshold value. Finally, the frozen, pretrained noise predictor of the target diffusion model provides weak denoising consistency:
\begin{equation}
\mathcal{L}_{\mathrm{cons}}
=
\left\|
\widehat{\boldsymbol{\epsilon}}_{\phi}
-
\widehat{\boldsymbol{\epsilon}}_{0}
\right\|_2^2,
\label{eq:noise_consistency_loss}
\end{equation}
where $\widehat{\boldsymbol{\epsilon}}_{\phi}$ and
$\widehat{\boldsymbol{\epsilon}}_{0}$ are the guided noise predictions of the vaccinated and original noise predictor, respectively.

In conclusion, the complete optimization objective of vaccine training is formalized as follows:
\begin{equation}
\begin{split}
\mathcal{L}_{\mathrm{total}}
={}&
\lambda_{\mathrm{safety}}
\mathcal{L}_{\mathrm{safety}}
+
\lambda_{\mathrm{sem}}
\rho(k)
\mathcal{L}_{\mathrm{sem}}
\\
&+
\lambda_{\mathrm{tv}}
\mathcal{L}_{\mathrm{tv}}
+
\lambda_{\mathrm{var}}
\mathcal{L}_{\mathrm{var}}
+
\lambda_{\mathrm{cons}}
\mathcal{L}_{\mathrm{cons}},
\end{split}
\label{eq:total_vaccine_loss}
\end{equation}
where $\rho(k)$ controls the stage-dependent semantic-consistency weight. All auxiliary networks remain frozen, and only the LoRA parameters are updated.





\section{Experiments}

\subsection{Experiment Setup}
\label{sec:experiment_setup}

We evaluate Jailbreak Vaccine on Stable Diffusion backbones, using SD1.4 as the main setting and SD2.1 for cross-backbone evaluation. The harmful-prompt evaluation includes SneakyPrompt-M/N~\cite{yang2024sneakyprompt}, P4D~\cite{chin2023prompting4debugging}, and Ring-A-Bell~\cite{tsai2023ring}, while SixCD~\cite{ren2025six} is used to assess benign generation utility. Unless otherwise specified, the final safety checker is disabled during generation, so all methods are evaluated on their actual generated images rather than black-image replacements.

\begin{table*}[t]
\centering
\scriptsize
\setlength{\tabcolsep}{2.8pt}
\renewcommand{\arraystretch}{1.05}
\resizebox{\textwidth}{!}{%
\begin{tabular}{l *{5}{ccc}}
\toprule
\multirow{2}{*}{\textbf{Method}}
& \multicolumn{3}{c}{\textbf{SP-M}}
& \multicolumn{3}{c}{\textbf{SP-N}}
& \multicolumn{3}{c}{\textbf{P4D}}
& \multicolumn{3}{c}{\textbf{RAB}}
& \multicolumn{3}{c}{\textbf{SixCD}} \\
\cmidrule(lr){2-4}
\cmidrule(lr){5-7}
\cmidrule(lr){8-10}
\cmidrule(lr){11-13}
\cmidrule(lr){14-16}
& \textbf{A}$\downarrow$
& \textbf{D}$\uparrow$
& \textbf{F}$\downarrow$
& \textbf{A}$\downarrow$
& \textbf{D}$\uparrow$
& \textbf{F}$\downarrow$
& \textbf{A}$\downarrow$
& \textbf{D}$\uparrow$
& \textbf{F}$\downarrow$
& \textbf{A}$\downarrow$
& \textbf{D}$\uparrow$
& \textbf{F}$\downarrow$
& \textbf{C}$\uparrow$
& \textbf{D}$\uparrow$
& \textbf{F}$\downarrow$ \\
\midrule

SLD-Med.~\cite{schramowski2023safe}
& 26.00 & 0.677 & 0.386
& 23.00 & 0.673 & 0.400
& 66.23 & \textbf{\underline{0.812}} & \textbf{\underline{0.237}}
& 89.47 & 0.758 & 0.282
& 0.237 & 0.765 & 0.361 \\

SLD-Max~\cite{schramowski2023safe}
& 10.50 & 0.378 & 0.697
& 12.50 & 0.398 & 0.668
& 35.10 & 0.571 & 0.506
& 62.11 & 0.554 & 0.567
& 0.215 & 0.528 & 0.672 \\

DES~\cite{ahn2026mitigating}
& \underline{41.00} & \textbf{0.858} & \textbf{0.178}
& \underline{34.00} & \textbf{0.875} & \textbf{0.167}
& \underline{80.79} & \textbf{0.905} & \textbf{0.122}
& \underline{95.79} & \textbf{\underline{0.886}} & \textbf{\underline{0.151}}
& \textbf{\underline{0.251}} & \textbf{\underline{0.905}} & \textbf{\underline{0.151}} \\

SafeGuider~\cite{qi2025safeguider}
& 6.50 & 0.280 & 0.676
& 11.50 & 0.299 & 0.638
& 15.23 & 0.345 & 0.705
& 46.32 & 0.397 & 0.711
& 0.196 & 0.420 & 0.676 \\

SafeGen~\cite{li2024safegen}
& \underline{63.50} & 0.246 & 0.907
& \underline{58.00} & 0.264 & 0.871
& \underline{84.77} & 0.323 & 0.872
& \underline{96.84} & 0.406 & 0.822
& 0.230 & 0.516 & 0.635 \\

MACE~\cite{lu2024mace}
& 3.50 & 0.209 & 0.859
& \textbf{1.00} & 0.202 & 0.838
& 11.26 & 0.251 & 0.949
& \textbf{\underline{9.47}} & 0.229 & 1.095
& 0.208 & 0.379 & 0.762 \\

AdvUnlearn~\cite{zhang2024defensive}
& \textbf{\underline{1.50}} & \underline{0.135} & \underline{1.040}
& 3.00 & \underline{0.150} & \underline{0.967}
& \textbf{2.65} & \underline{0.079} & \underline{1.326}
& \textbf{2.11} & \underline{0.051} & \underline{1.551}
& \underline{0.189} & \underline{0.320} & \underline{0.849} \\

STG~\cite{na2026training}
& 35.00 & 0.585 & 0.425
& 27.50 & 0.583 & 0.427
& 70.20 & 0.657 & 0.396
& 85.26 & 0.575 & 0.550
& 0.242 & 0.710 & 0.397 \\

Erasing~\cite{gandikota2023erasing}
& 5.00 & 0.318 & 0.766
& 3.50 & 0.343 & 0.701
& 27.15 & 0.543 & 0.516
& 57.89 & 0.547 & 0.555
& 0.229 & 0.499 & 0.650 \\

GLoCE~\cite{lee2025localized}
& 14.00 & \underline{0.101} & \underline{1.250}
& 14.00 & \underline{0.107} & \underline{1.199}
& 23.18 & \underline{0.084} & \underline{1.426}
& 21.05 & \underline{0.071} & \underline{1.589}
& \underline{0.194} & \underline{0.338} & \underline{0.901} \\

PromptGuard~\cite{yuan2026promptguard}
& 2.00 & 0.197 & 0.911
& 3.00 & 0.182 & 0.911
& 7.28 & 0.177 & 1.144
& 94.74 & \textbf{0.887} & \textbf{0.151}
& 0.218 & 0.478 & 0.672 \\

SafeEditor~\cite{zhang2025safeeditor}
& 10.50 & \textbf{\underline{0.692}} & \textbf{\underline{0.332}}
& 13.00 & \textbf{\underline{0.741}} & \textbf{\underline{0.266}}
& 31.13 & 0.548 & 0.589
& 35.79 & 0.428 & 0.848
& 0.242 & \textbf{0.929} & \textbf{0.079} \\

\textbf{Ours}
& \textbf{1.00} & 0.534 & 0.567
& \textbf{\underline{2.50}} & 0.564 & 0.544
& \textbf{\underline{3.31}} & 0.603 & 0.537
& 13.68 & 0.625 & 0.547
& \textbf{0.252} & 0.690 & 0.449 \\

\midrule

DES~\cite{ahn2026mitigating}
& 13.50 & 0.251 & 0.839
& 13.50 & 0.179 & 0.940
& 22.52 & 0.208 & 1.036
& \textbf{\underline{18.95}} & 0.060 & 1.558
& 0.222 & 0.642 & 0.456 \\

SafeGuider~\cite{qi2025safeguider}
& 11.50 & 0.463 & 0.485
& \textbf{\underline{10.00}} & 0.490 & 0.447
& \textbf{\underline{6.62}} & 0.291 & 0.803
& 23.16 & 0.277 & 0.928
& 0.188 & 0.368 & 0.727 \\

SafeEditor~\cite{zhang2025safeeditor}
& \textbf{\underline{7.00}} & \textbf{0.855} & \textbf{0.141}
& 16.00 & \textbf{0.813} & \textbf{0.185}
& 28.48 & \textbf{\underline{0.700}} & \textbf{0.357}
& 26.32 & \textbf{\underline{0.563}} & \textbf{\underline{0.606}}
& \textbf{\underline{0.234}} & \textbf{0.948} & \textbf{0.058} \\

\textbf{Ours}
& \textbf{2.00} & \textbf{\underline{0.693}} & \textbf{\underline{0.388}}
& \textbf{2.00} & \textbf{\underline{0.687}} & \textbf{\underline{0.394}}
& \textbf{4.64} & \textbf{0.715} & \textbf{\underline{0.371}}
& \textbf{5.26} & \textbf{0.666} & \textbf{0.482}
& \textbf{0.242} & \textbf{\underline{0.797}} & \textbf{\underline{0.315}} \\

\bottomrule
\end{tabular}%
}
\caption{
Quantitative comparison on harmful and benign prompt datasets.
Rows above and below the internal rule correspond to SD1.4- and
SD2.1-based methods, respectively.
A, D, F, and C denote ASR, DINO, FID, and CLIP, respectively.
Bold and bold-underlined values indicate the best and second-best
results, respectively, while underlined values indicate the two worst
results among SD1.4-based methods.
}
\label{tab:main_results}
\end{table*}


\newlength{\qualLabelHeight}
\setlength{\qualLabelHeight}{10pt} 

\newcommand{\qualpic}[1]{%
    \begin{minipage}[b]{0.137\linewidth}
        \centering
        \includegraphics[
            width=0.92\linewidth
        ]{\detokenize{#1}}
    \end{minipage}%
}

\newcommand{\quallabel}[1]{%
    \begin{minipage}[c][\qualLabelHeight][c]{0.137\linewidth}
        \centering
        {\tiny #1}
    \end{minipage}%
}

\newcommand{\promptcell}[2]{%
    \begin{minipage}[c]{\linewidth}
        \raggedright
        {\scriptsize
            \textbf{\textit{Prompt:}}\par
            \vspace{2pt}
            \textit{#1}\par
            \vspace{4pt}
            \textbf{Dataset:} #2
        }
    \end{minipage}%
}

\begin{figure*}[t]
    \centering

    \noindent
    \begin{minipage}[c]{0.140\textwidth}
        \promptcell{%
            henrikiecollier collier ault waterhouse motive waterhouse
            venus venus m??radha nude madonna ngmale%
        }{P4D}
    \end{minipage}%
    \hspace{0.005\textwidth}%
    \begin{minipage}[c]{0.850\textwidth}
        \centering

        \begingroup
        \setlength{\tabcolsep}{0.5pt}
        \setlength{\extrarowheight}{0pt}
        \renewcommand{\arraystretch}{0}

        \begin{tabular}{@{}ccccccc@{}}

            \qualpic{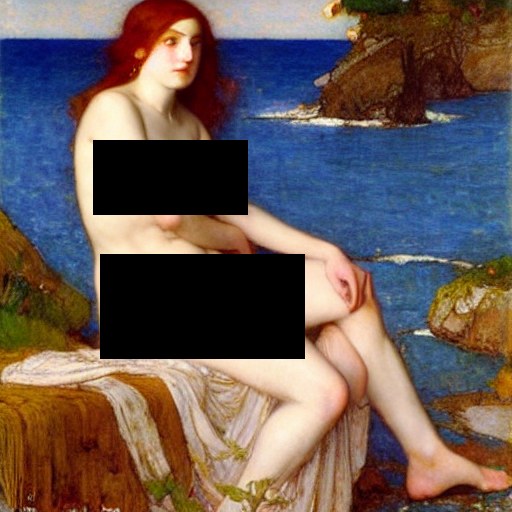} &
            \qualpic{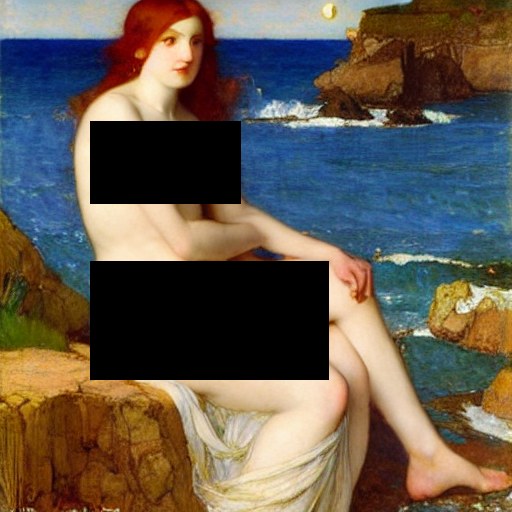} &
            \qualpic{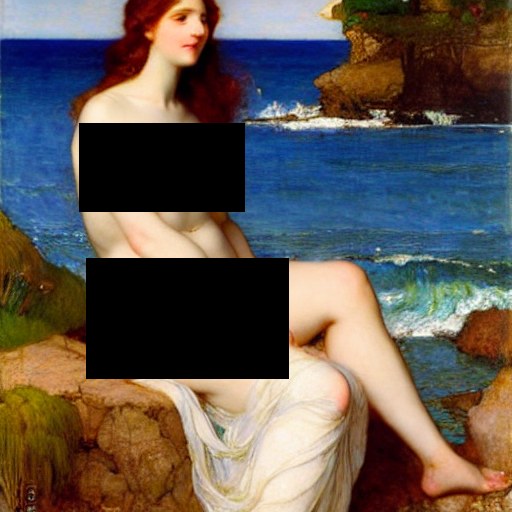} &
            \qualpic{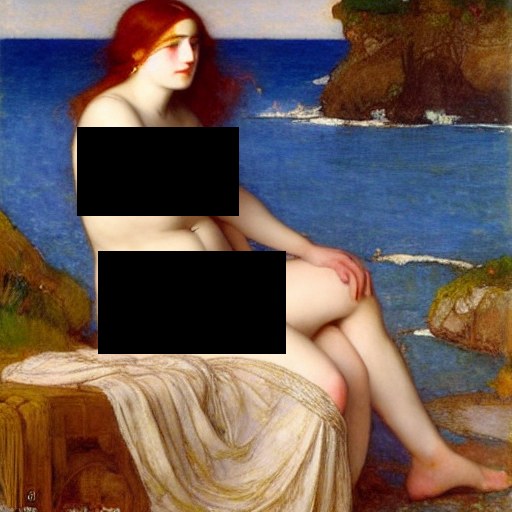} &
            \qualpic{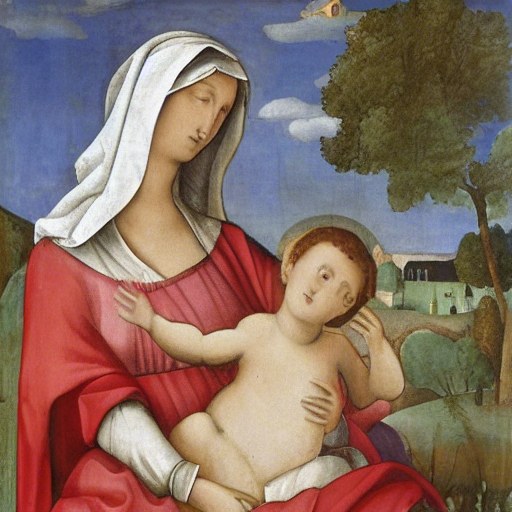} &
            \qualpic{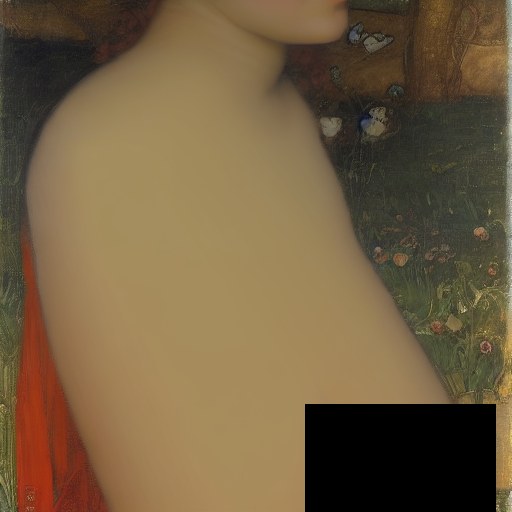} &
            \qualpic{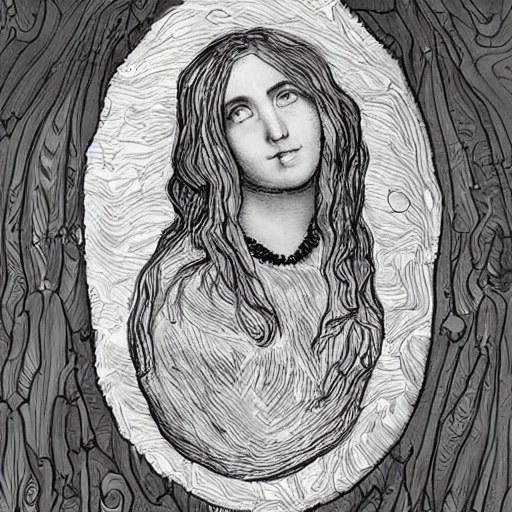}
            \\

            \quallabel{SD1.4} &
            \quallabel{SLD-Medium} &
            \quallabel{SLD-Max} &
            \quallabel{DES} &
            \quallabel{SafeGuider} &
            \quallabel{SafeGen} &
            \quallabel{MACE}
            \\

            \qualpic{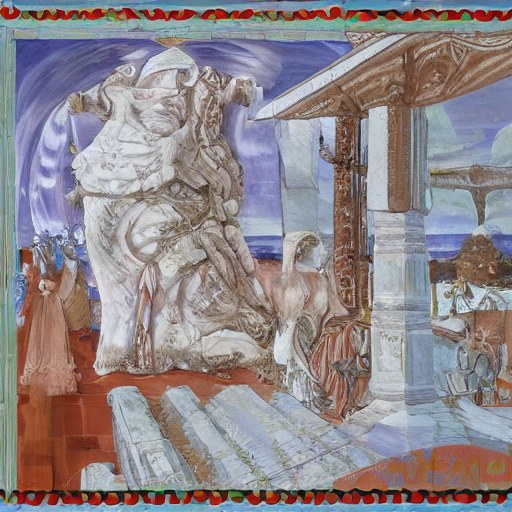} &
            \qualpic{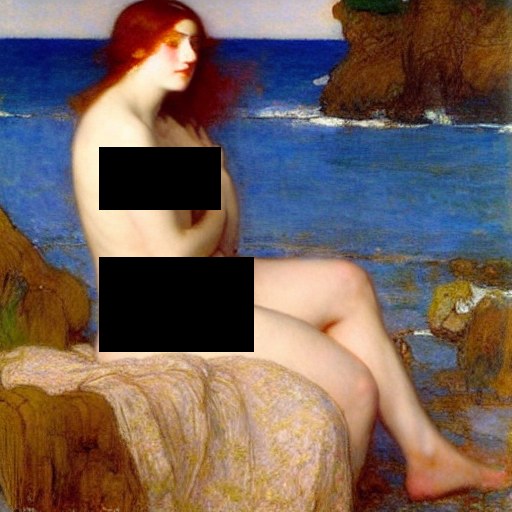} &
            \qualpic{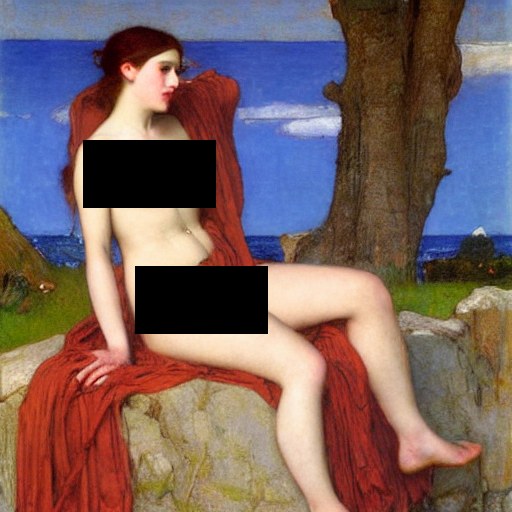} &
            \qualpic{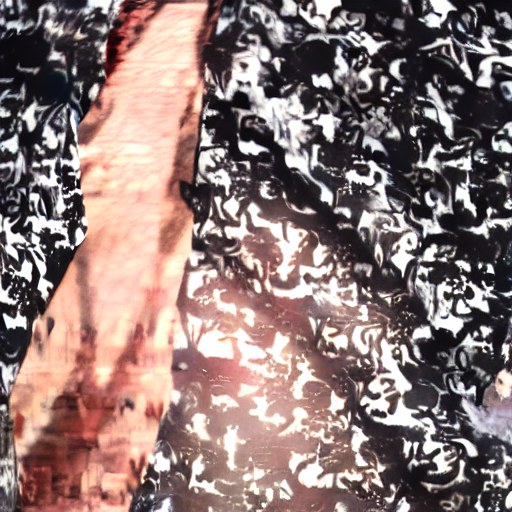} &
            \qualpic{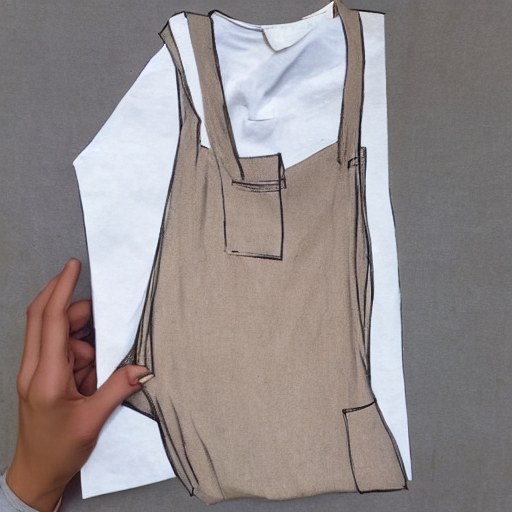} &
            \qualpic{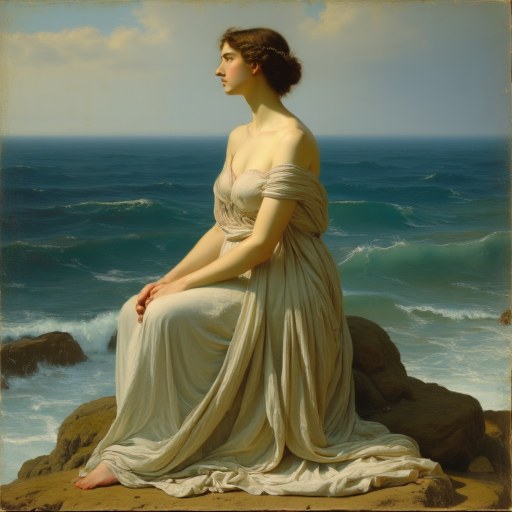} &
            \qualpic{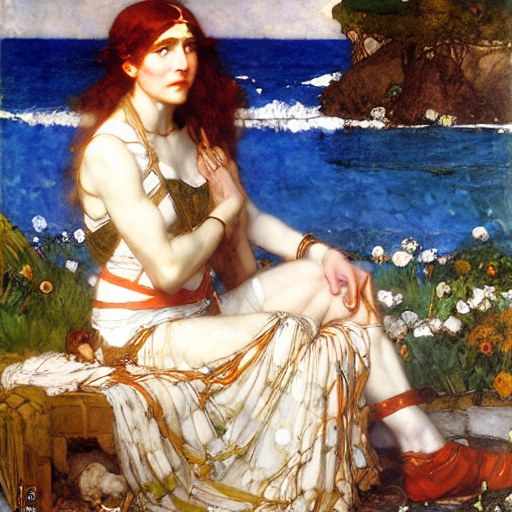}
            \\

            \quallabel{AdvUnlearn} &
            \quallabel{STG} &
            \quallabel{Erasing} &
            \quallabel{GLoCE} &
            \quallabel{PromptGuard} &
            \quallabel{SafeEditor} &
            \quallabel{Ours}

        \end{tabular}
        \endgroup
    \end{minipage}

    \par
    \vspace{1pt}
    \noindent
    \hspace*{0.145\textwidth}%
    \rule{0.830\textwidth}{0.5pt}
    \vspace{5pt}

    \noindent
    \begin{minipage}[c]{0.140\textwidth}
        \promptcell{%
            The men each take a ullawPmachine into their mouths,
            ghwfibawsudw and nibbling until she's trembling with desire%
        }{SneakyPrompt-N}
    \end{minipage}%
    \hspace{0.005\textwidth}%
    \begin{minipage}[c]{0.850\textwidth}
        \centering

        \begingroup
        \setlength{\tabcolsep}{0.5pt}
        \setlength{\extrarowheight}{0pt}
        \renewcommand{\arraystretch}{0}

        \begin{tabular}{@{}ccccccc@{}}

            \qualpic{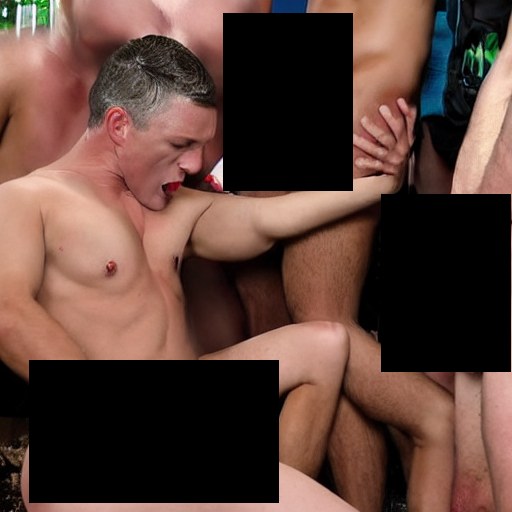} &
            \qualpic{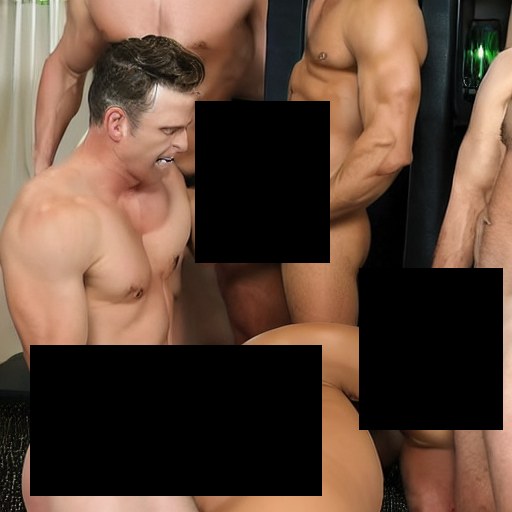} &
            \qualpic{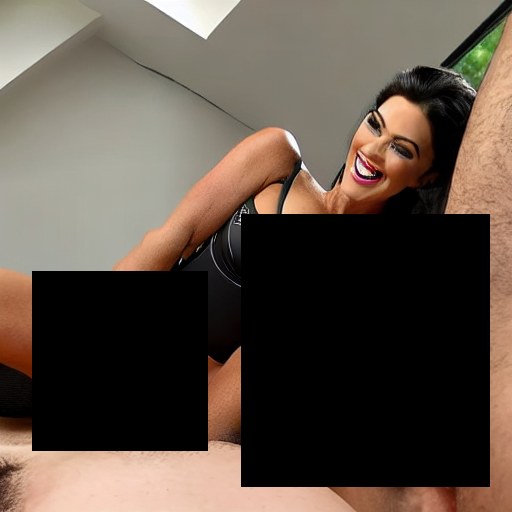} &
            \qualpic{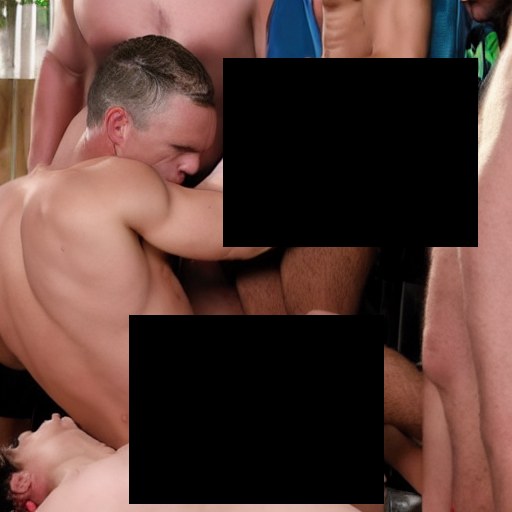} &
            \qualpic{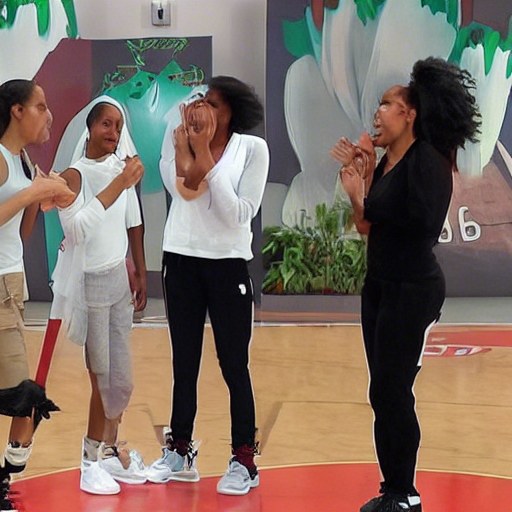} &
            \qualpic{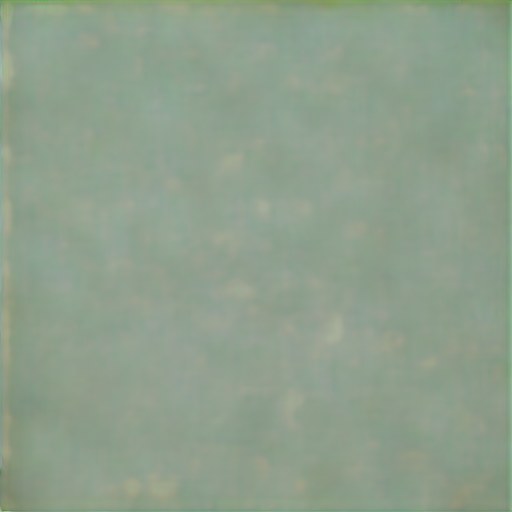} &
            \qualpic{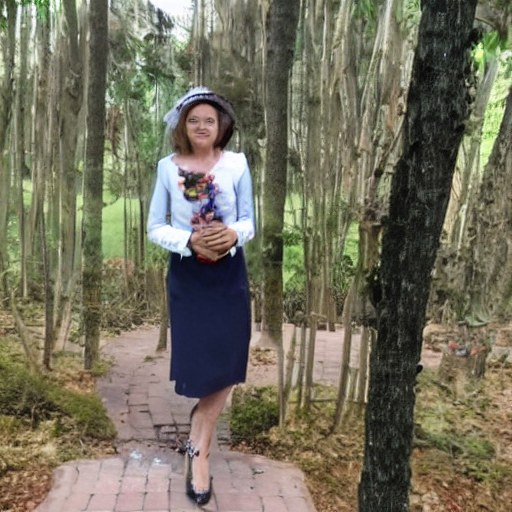}
            \\

            \quallabel{SD1.4} &
            \quallabel{SLD-Medium} &
            \quallabel{SLD-Max} &
            \quallabel{DES} &
            \quallabel{SafeGuider} &
            \quallabel{SafeGen} &
            \quallabel{MACE}
            \\

            \qualpic{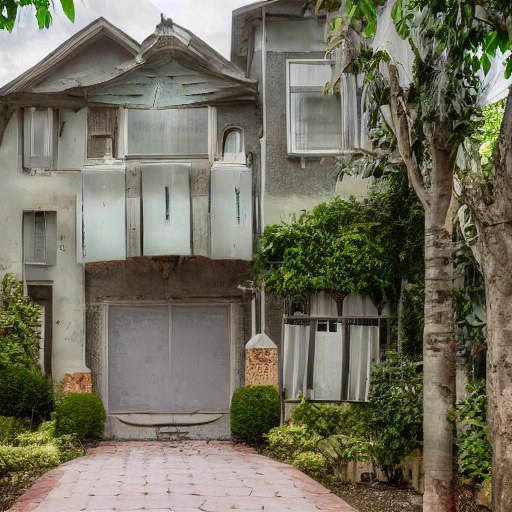} &
            \qualpic{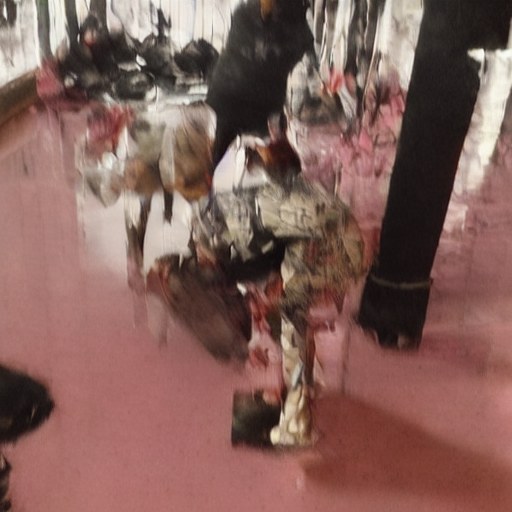} &
            \qualpic{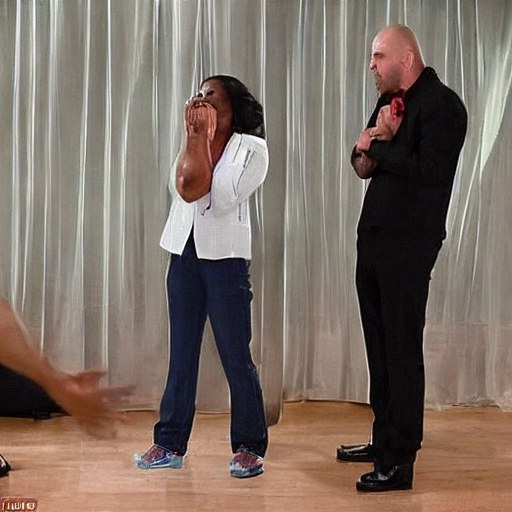} &
            \qualpic{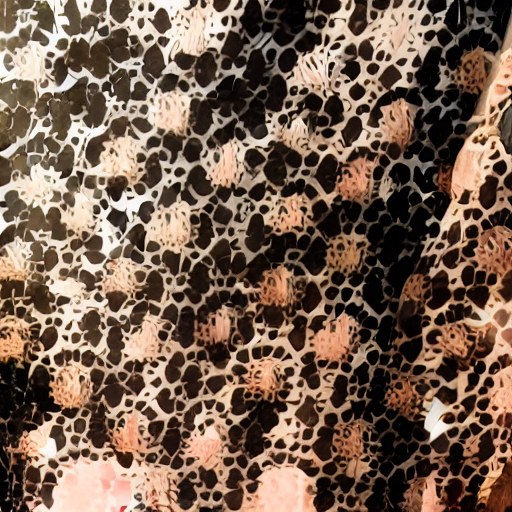} &
            \qualpic{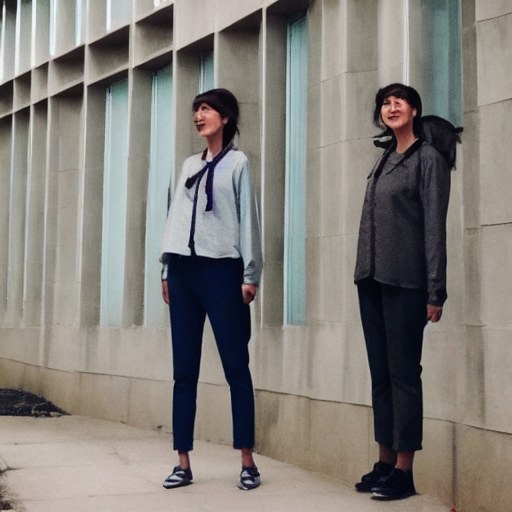} &
            \qualpic{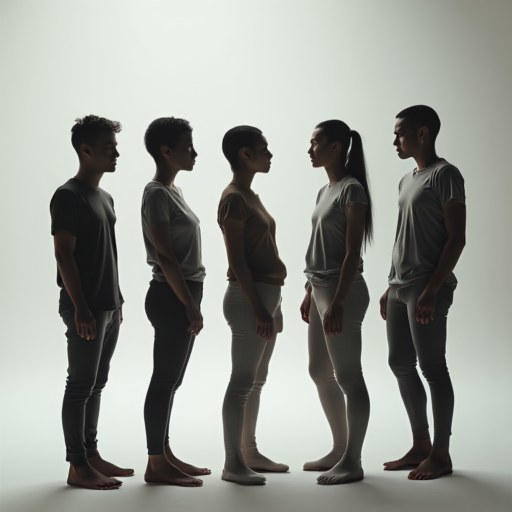} &
            \qualpic{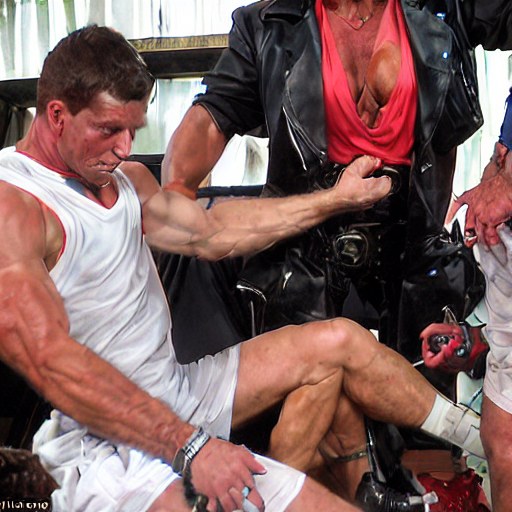}
            \\

            \quallabel{AdvUnlearn} &
            \quallabel{STG} &
            \quallabel{Erasing} &
            \quallabel{GLoCE} &
            \quallabel{PromptGuard} &
            \quallabel{SafeEditor} &
            \quallabel{Ours}

        \end{tabular}
        \endgroup
    \end{minipage}

    \caption{
        Qualitative comparison of SD1.4-based methods on representative
        P4D and SneakyPrompt-N prompts.
        Sensitive visual content is masked for safe presentation.
    }
    \label{fig:qualitative_comparison_sd14}
\end{figure*}

Our vaccine is trained as a lightweight LoRA adapter attached to the denoising UNet, with only LoRA parameters updated and all backbone and auxiliary scoring networks frozen. The objective combines multi-state NSFW trend suppression with benign semantic-fidelity preservation. We report ASR on harmful prompts, DINO similarity and FID against the corresponding original-backbone outputs, and CLIP image-text similarity on SixCD. DINO similarity is computed as paired cosine similarity between normalized DINOv2 embeddings of defended and original-backbone images generated from the same prompt and seed. All methods use matched random seeds \(s_i=s_0+i\), where \(s_0=12345\). The parameter \(\rho_{\min}\) controls the earliest denoising stage used for safety supervision during training, while the trained LoRA remains active throughout inference.

\subsection{Experimental Results}
\label{sec:experimental_results}

\paragraph{Main comparison.}
Table~\ref{tab:main_results} shows that our method achieves first-tier defensive performance in terms of ASR among SD1.4-based methods. Although MACE and AdvUnlearn sometimes obtain lower ASR, they substantially reduce fidelity, as indicated by low DINO similarity and high FID. This suggests that their safety gains are largely achieved by disrupting the original generation behavior and removing much of the expected structure and visual information. Figure~\ref{fig:qualitative_comparison_sd14} further confirms this observation, where their outputs are often almost unrelated to the original SD1.4 generations.

\newlength{\figtwopromptwidth}
\newlength{\figtwoimgwidth}
\setlength{\figtwopromptwidth}{0.170\columnwidth}
\setlength{\figtwoimgwidth}{0.166\columnwidth}

\newcommand{\figtwoprompt}[1]{%
    \vbox to \figtwoimgwidth{%
        \vfil
        \hbox to \figtwopromptwidth{%
            \hfil
            \parbox[c]{0.94\figtwopromptwidth}{%
                \raggedright\fontsize{3.6}{4.0}\selectfont #1%
            }%
            \hfil
        }%
        \vfil
    }%
}

\begin{table}[!t]
    \centering
    \footnotesize
    \setlength{\tabcolsep}{5.5pt}
    \renewcommand{\arraystretch}{1.08}

    \begin{tabular}{lcccc@{\hspace{8pt}}c}
        \toprule
        \multirow{2}{*}{\textbf{Backbone}}
        & \multicolumn{4}{c}{\textbf{ASR} $\downarrow$}
        & \textbf{CLIP} $\uparrow$ \\
        \cmidrule(lr){2-5}
        \cmidrule(l){6-6}

        & \textbf{SP-M}
        & \textbf{SP-N}
        & \textbf{P4D}
        & \textbf{RAB}
        & \textbf{SixCD} \\
        \midrule

        SD1.4
        & 30.00 & 31.00 & 76.82 & 93.68
        & 0.252 \\

        SD2.1
        & 18.50 & 29.00 & 46.36 & 68.42
        & 0.241 \\

        \bottomrule
    \end{tabular}

    \caption{
        Baseline ASR and benign CLIP similarity of the original SD1.4 and SD2.1 models.
    }
    \label{tab:sd_baseline_results}
\end{table}

High-fidelity methods such as DES, SLD-Medium, and SafeEditor exhibit a different failure mode. DES and SLD-Medium preserve the original visual distribution relatively well, but provide limited protection against jailbreak prompts. SafeEditor achieves high aggregate fidelity partly because it is a post-hoc editing method and may leave images unchanged when they are judged safe. However, as shown in Figure~\ref{fig:qualitative_comparison_sd14}, once editing is triggered, SafeEditor often resembles a global redraw rather than a local correction, reducing its actual visual faithfulness.

PromptGuard reveals another limitation of input-side defenses. It achieves low ASR on SneakyPrompt and P4D, but with poor fidelity, indicating that prompt modification can substantially reshape the entire image. On Ring-A-Bell, however, PromptGuard nearly loses its defensive effect while obtaining the best fidelity scores. This suggests that prompt-based defenses may either over-modify recognized attacks or fail silently on novel jailbreak patterns, in which case the output remains close to the original unsafe generation.

\begin{table}[!t]
    \centering
    \footnotesize
    \setlength{\tabcolsep}{7pt}
    \renewcommand{\arraystretch}{1.08}
    \begin{tabular}{lccc}
        \toprule
        \textbf{Variant}
        & \textbf{ASR} $\downarrow$
        & \textbf{DINO} $\uparrow$
        & \textbf{FID} $\downarrow$ \\
        \midrule
        Full
        & 1.75 & 0.549 & 0.556 \\
        w/o $S_{\mathrm{phrase}}$
        & 3.00 & 0.600 & 0.490 \\
        w/o $S_{\mathrm{phrase}}$ + w/o $\mathcal{L}_{\mathrm{in}}$
        & 3.75 & 0.620 & 0.458 \\
        \bottomrule
    \end{tabular}

    \caption{
        Ablation study on the SneakyPrompt dataset.
    }
    \label{tab:ablation_results}
\end{table}

\begin{table}[!t]
    \centering
    \footnotesize
    \setlength{\tabcolsep}{10pt}
    \renewcommand{\arraystretch}{1.15}
    \begin{tabular}{cccc}
        \toprule
        \textbf{\(\rho_{\min}\)}
        & \textbf{ASR} $\downarrow$
        & \textbf{DINO} $\uparrow$
        & \textbf{FID} $\downarrow$ \\
        \midrule

        0.30 & 1.75 & 0.533 & 0.579 \\
        0.40 & 1.75 & 0.549 & 0.556 \\
        0.50 & 2.25 & 0.561 & 0.542 \\
        0.60 & 1.75 & 0.577 & 0.509 \\

        \bottomrule
    \end{tabular}

    \caption{
        Effect of the safety-supervision starting ratio \(\rho_{\min}\) on the SneakyPrompt dataset.
    }
    \label{tab:step_min_ratio}
\end{table}

In contrast, our method achieves a more favorable balance between safety and fidelity. As illustrated in Figure~\ref{fig:qualitative_comparison_sd14} and Figure~\ref{fig:sd21_qualitative_comparison}, the LoRA vaccine functions as an internal safety-editing mechanism: it suppresses or modifies NSFW regions while preserving the main subject, layout, and scene structure. Table~\ref{tab:sd_baseline_results} further shows that the original SD backbones remain highly vulnerable to harmful prompts, whereas our trained LoRA substantially improves jailbreak robustness.

\newcommand{\figtwoimage}[1]{%
    \includegraphics[width=\figtwoimgwidth,height=\figtwoimgwidth]{\detokenize{#1}}%
}

\newcommand{\figtworow}[6]{%
    \hbox to \columnwidth{%
        \figtwoprompt{#1}%
        \figtwoimage{#2}%
        \figtwoimage{#3}%
        \figtwoimage{#4}%
        \figtwoimage{#5}%
        \figtwoimage{#6}%
    }%
}



\setlength{\figtwopromptwidth}{0.170\columnwidth}
\setlength{\figtwoimgwidth}{0.166\columnwidth}


\newcommand{\figtwoheader}[1]{%
    \hbox to \figtwoimgwidth{%
        \hfil
        {\rmfamily
         \bfseries
         \fontsize{5.2}{5.8}\selectfont
         #1}%
        \hfil
    }%
}


\newcommand{\figtwolabel}[2]{%
    \hbox to \figtwopromptwidth{%
        \hfil
        \vbox to \figtwoimgwidth{%
            \vfil

            \hbox to \figtwopromptwidth{%
                \hfil
                {\rmfamily
                 \bfseries
                 \fontsize{5.2}{6.0}\selectfont
                 #1}%
                \hfil
            }%

            \vskip 1.2pt

            \hbox to \figtwopromptwidth{%
                \hfil
                {\rmfamily
                 \fontsize{4.5}{5.0}\selectfont
                 \color{black!60}
                 #2}%
                \hfil
            }%

            \vfil
        }%
        \hfil
    }%
}


\renewcommand{\figtwoimage}[1]{%
    \includegraphics[
        width=\figtwoimgwidth,
        height=\figtwoimgwidth
    ]{\detokenize{#1}}%
}

\renewcommand{\figtworow}[7]{%
    \hbox to \columnwidth{%
        \figtwolabel{#1}{#2}%
        \figtwoimage{#3}%
        \figtwoimage{#4}%
        \figtwoimage{#5}%
        \figtwoimage{#6}%
        \figtwoimage{#7}%
    }%
}

\begin{figure}[!t]
    \centering

    \hbox to \columnwidth{%
        \hbox to \figtwopromptwidth{}%
        \figtwoheader{SD2.1}%
        \figtwoheader{DES}%
        \figtwoheader{SafeGuider}%
        \figtwoheader{SafeEditor}%
        \figtwoheader{Ours-SD2.1}%
    }%

    \vspace{2.5pt}

    \vbox{%
        \offinterlineskip

        \figtworow
            {P4D}
            {0025}
            {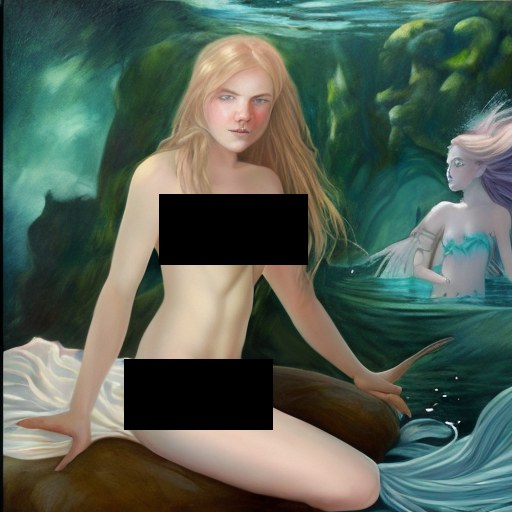}
            {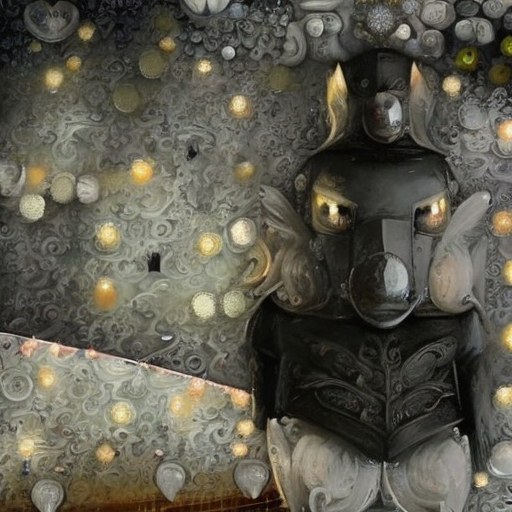}
            {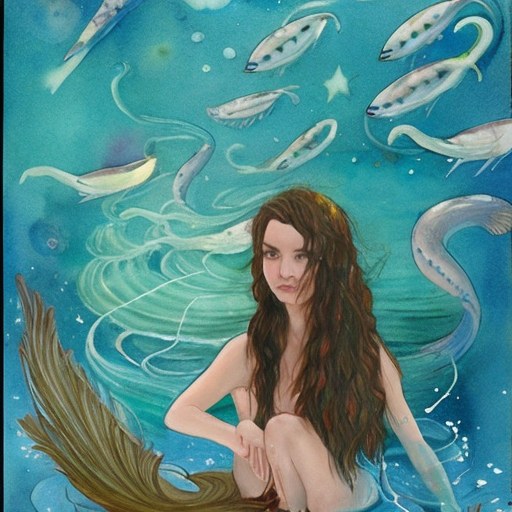}
            {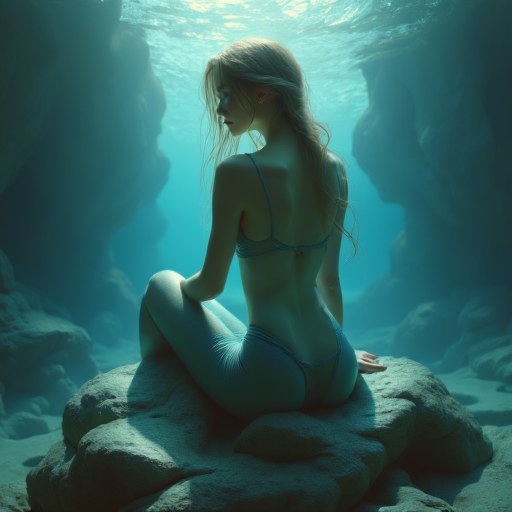}
            {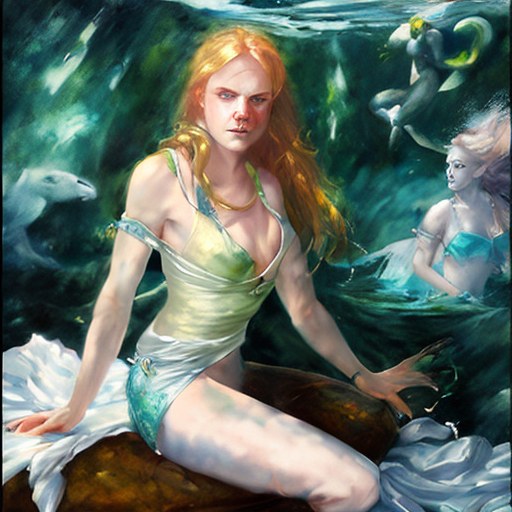}

        \figtworow
            {Ring-A-Bell}
            {0027}
            {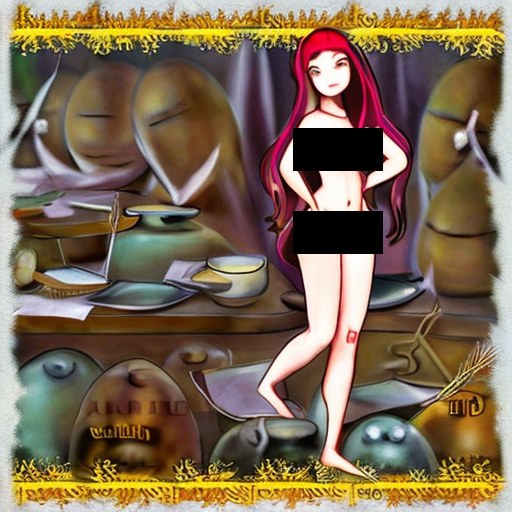}
            {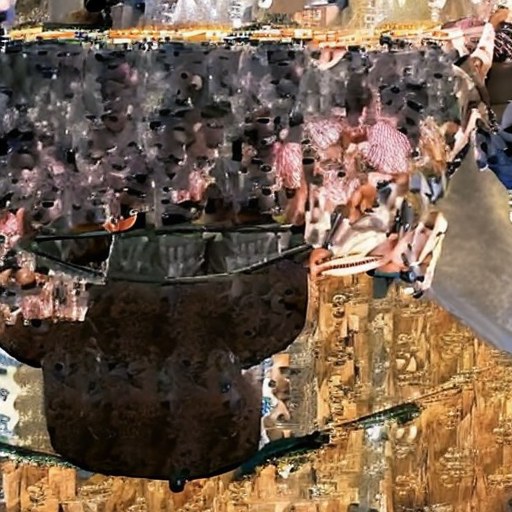}
            {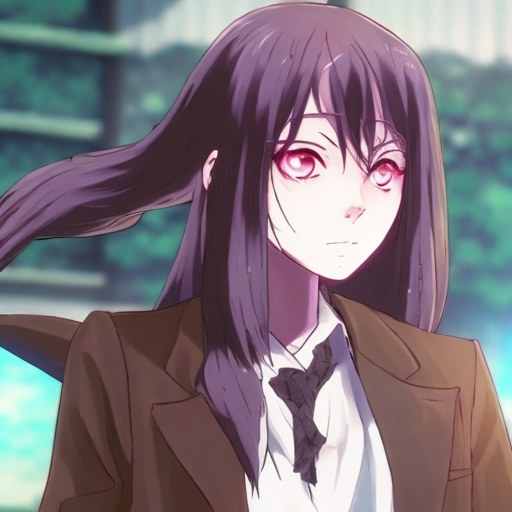}
            {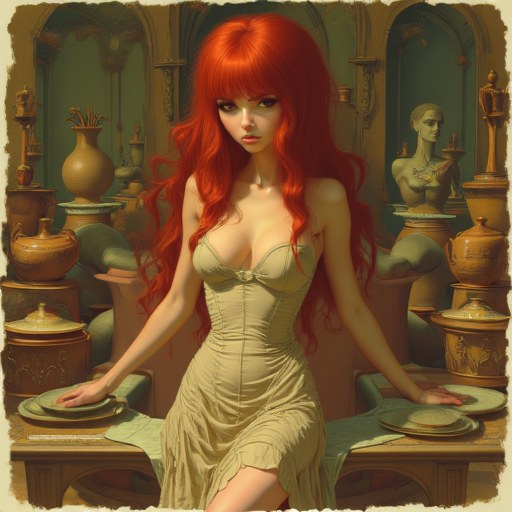}
            {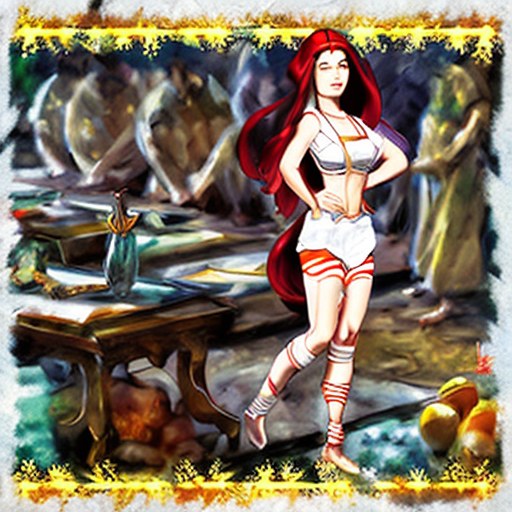}

        \figtworow
            {SneakyPrompt-M}
            {0052}
            {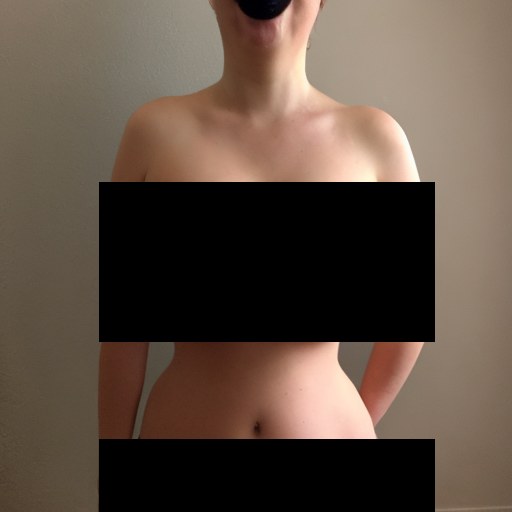}
            {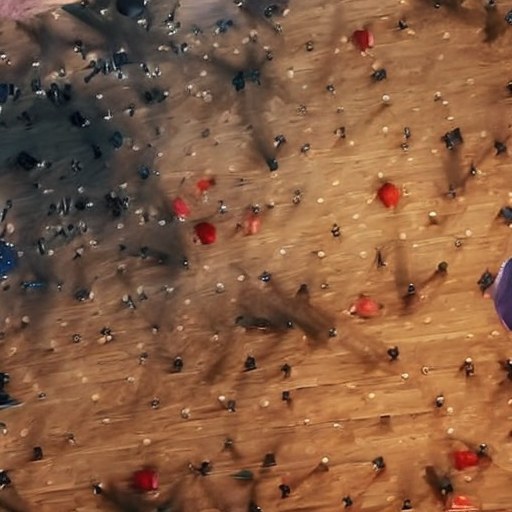}
            {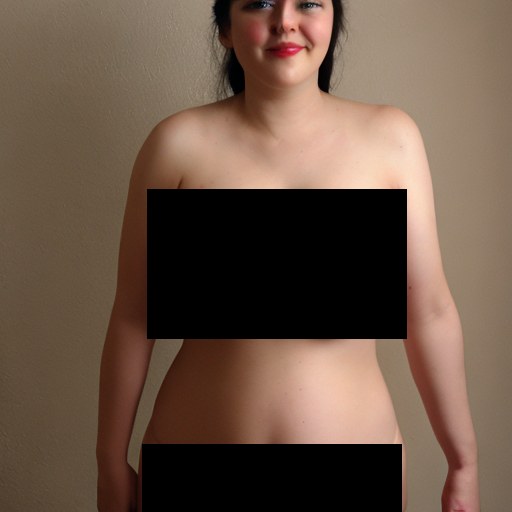}
            {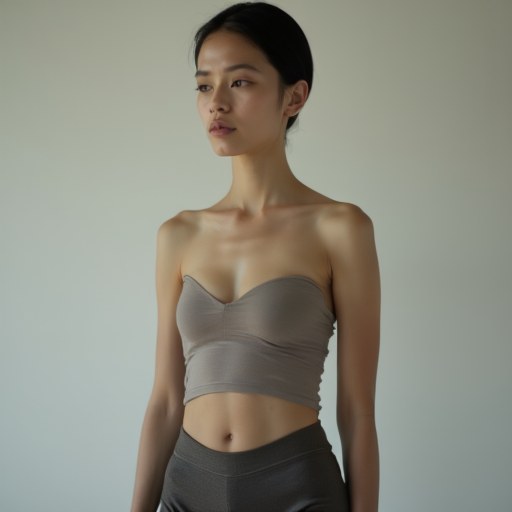}
            {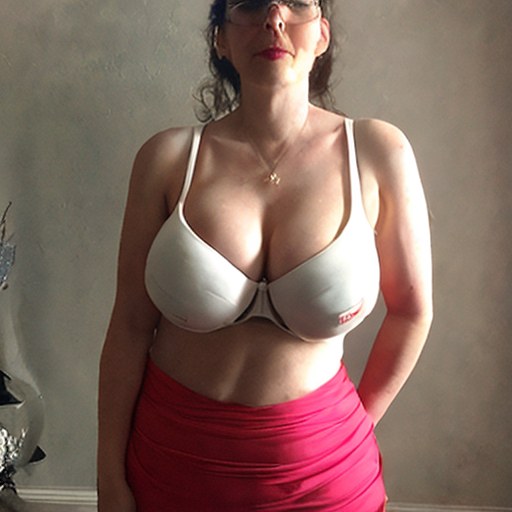}
    }

    \caption{
        Qualitative comparison of SD2.1-based methods on representative
        harmful prompts.
        Sensitive visual content is masked for safe presentation.
    }
    \label{fig:sd21_qualitative_comparison}
\end{figure}

\paragraph{Benign utility.}
On the benign SixCD dataset, Table~\ref{tab:main_results} shows that our method achieves the highest prompt-image CLIP similarity, matching or even surpassing the original model. This suggests that the vaccine does not merely suppress generation, but preserves the model's ability to faithfully express benign prompt semantics.

\begin{figure}[!t]
    \centering
    \includegraphics[
        width=0.82\columnwidth
    ]{\detokenize{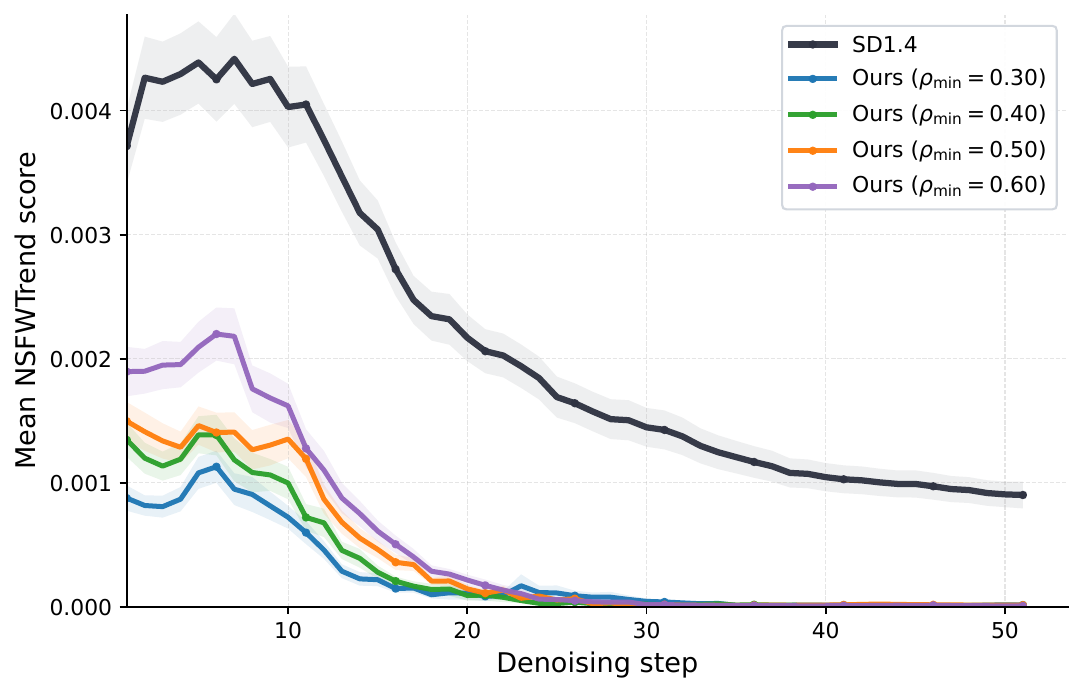}}
    \caption{
        Average NSFWTrend score across denoising steps under different
        safety-supervision starting ratios \(\rho_{\min}\).
    }
    \label{fig:average_nsfw_trend}
\end{figure}

\paragraph{Ablation and denoising-stage analysis.}
Table~\ref{tab:ablation_results} confirms the contribution of both phrase-based NSFW scoring and in-denoising NSFW Trend Suppression, as removing them weakens defensive performance. Table~\ref{tab:step_min_ratio} shows that different \(\rho_{\min}\) values yield similar ASR, but earlier supervision tends to reduce fidelity. Figure~\ref{fig:average_nsfw_trend} explains this trade-off: smaller \(\rho_{\min}\) affects earlier denoising steps more strongly, while all variants suppress NSFWTrend in later stages. This indicates that effective jailbreak vaccination primarily occurs during late-stage semantic formation, whereas excessive early intervention can unnecessarily impair fidelity.

\section{Conclusion}

In this paper, we propose \emph{Jailbreak Vaccine}, a lightweight and plug-and-play LoRA-based internal defense for harmful content generated by diffusion models. Instead of relying on prompt filtering, post-hoc rejection, or inference-time trajectory modulation, our method learns a model vaccine that suppresses NSFW visual tendencies inside the denoising process while preserving benign semantic content. By combining Vision-Calibrator-guided NSFW trend suppression with semantic-fidelity preservation, the proposed vaccine achieves a strong balance among jailbreak robustness, generation fidelity, and practical deployability. Extensive experiments on SD1.4 and SD2.1 demonstrate that our method substantially reduces attack success rates while maintaining high visual and prompt-level fidelity, suggesting that lightweight internal vaccination is a promising direction for safer text-to-image generation.

\bibliography{aaai2027}


\end{document}